\documentclass[11pt]{article}
\usepackage[T1]{fontenc}
\usepackage[utf8]{inputenc}
\usepackage{lmodern}
\usepackage[margin=1in]{geometry}
\usepackage{microtype,graphicx,booktabs,xcolor}
\usepackage[font=small,labelfont=bf]{caption}
\usepackage{algorithm,algorithmic}
\usepackage[round]{natbib}
\usepackage[hyphens]{url}
\usepackage{amsmath,amssymb,mathtools,amsthm}
\usepackage{tikz,enumitem,aliascnt}
\usepackage{hyperref}
\usepackage[capitalize,noabbrev]{cleveref}
\usetikzlibrary{arrows.meta,positioning}
\definecolor{ink}{HTML}{182F45}
\definecolor{blue}{HTML}{1759AD}
\definecolor{rust}{HTML}{AE4B16}
\definecolor{muted}{HTML}{52677B}
\newcommand{\lead}[1]{\par\smallskip\noindent\textbf{#1}\enspace\ignorespaces}
\newcommand{\R}{\mathbb R}

\newcommand{\eps}{\varepsilon}

\newcommand{\lean}[1]{\texttt{\small #1}}
\theoremstyle{plain}
\newtheorem{theorem}{Theorem}
\newaliascnt{lemma}{theorem}\newtheorem{lemma}[lemma]{Lemma}\aliascntresetthe{lemma}
\newaliascnt{corollary}{theorem}\newtheorem{corollary}[corollary]{Corollary}\aliascntresetthe{corollary}
\newaliascnt{proposition}{theorem}\newtheorem{proposition}[proposition]{Proposition}\aliascntresetthe{proposition}
\theoremstyle{definition}
\newtheorem{definition}{Definition}
\crefname{lemma}{Lemma}{Lemmas}\crefname{corollary}{Corollary}{Corollaries}\crefname{proposition}{Proposition}{Propositions}\crefname{definition}{Definition}{Definitions}
\crefname{appendix}{Appendix}{Appendices}
\crefname{algorithm}{Algorithm}{Algorithms}

\hypersetup{colorlinks,linkcolor=blue,citecolor=blue,urlcolor=blue,
  pdftitle={Approximate Graph Networks Contain Exact Dynamic Programs},pdfauthor={Danilo Numeroso}}
\title{\bfseries Approximate Graph Networks Contain Exact Dynamic Programs}
\author{Danilo Numeroso}
\date{December 2026}

\begin{document}
\maketitle

\begin{abstract}
Neural algorithmic reasoning trains networks to execute algorithms, in the hope that they inherit
their properties: exact answers, on inputs of any size. Whether this happens is usually judged by
accuracy on larger inputs, which measures how well a network imitates the algorithm. We ask a
different question: does the network contain the algorithm? The difficulty is that the algorithm may
be split among the coordinates of the hidden representations, so that the output is right and yet no
coordinate contains a solution. We prove that this cannot happen in accurate graph networks with
non-negative weights and min aggregation. For every pure dynamic program, accuracy on finitely many
instances implies that the exact algorithm is encoded in the parameters. The key idea is to offer
the same subproblem twice with different costs, which exposes every split that is not negligible. As
a consequence, the algorithm can be recovered, and two quantities measured on a given network
certify that it is exact on inputs of any size. All 240 networks that we train on such instances,
for six dynamic programs, satisfy these conditions. Moreover, we train networks for shortest paths
on graphs with at most 16 nodes. On grids with 16384 nodes more than a quarter of them have errors
above $100\%$, whereas the programs that we read from their parameters are exact on every graph of
this size. The main theorems are verified in Lean.
\end{abstract}

\section{Introduction}

Algorithms are exact, and they work on inputs of any size. Neural networks are neither exact nor
size-independent, but they are more flexible, and they can be trained where no algorithm applies
directly. Neural algorithmic reasoning \citep{nar} seeks to combine the two, by training networks to
execute classical algorithms. Graph neural networks are a natural choice, since one step of message
passing has the same structure as one step of dynamic programming \citep{xu20,dudzik}. They have
been trained to execute shortest paths, reachability and maximum flow, among others
\citep{neuralexec,xhonneux,ibarz,dar}. The hope behind this line of work is that the network
inherits the properties of the algorithm.

However, whether this happens is usually judged by accuracy on inputs larger than those seen in
training. Accuracy tells us how well a network imitates an algorithm. It does not tell us whether
the algorithm is there. A network that is right on almost every node may still compute something
else, and a network that loses accuracy on large graphs may have learnt the right rules and execute
them with small errors. Hence, we ask a different question: \emph{if a network executes an algorithm
approximately, does it contain the algorithm exactly?}

The question is difficult because node representations have many coordinates, and every message
mixes them. The algorithm may be split. For shortest paths, one coordinate could account for some
edges of a path and another one for the remaining edges, so that only their sum is the distance. The
output would be right, and yet no part of the network would compute a distance. \citet{wittig} point
out that several coordinates can cooperate in this way and return values that are too small. Their
guarantee for the Bellman--Ford algorithm assumes a single coordinate before the aggregation, and
they conjecture that a suitable training graph removes this assumption.

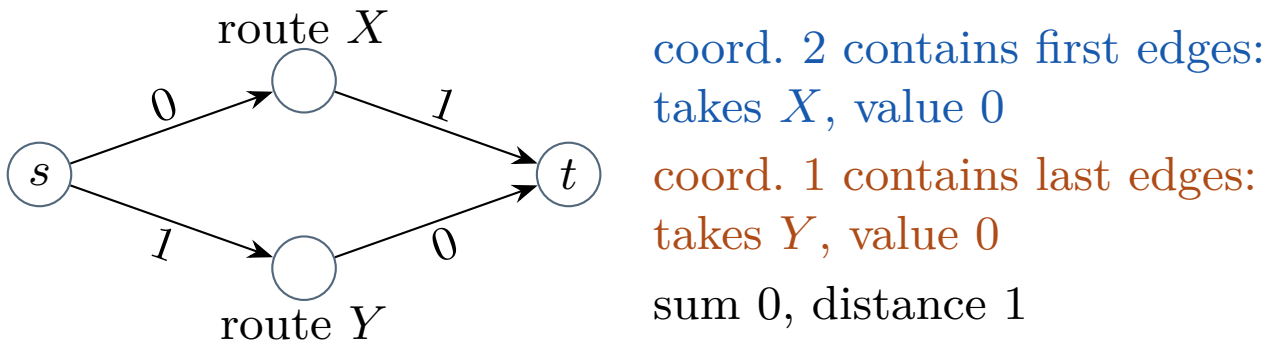
\begin{figure}[t]
\centering
\begin{tikzpicture}[font=\footnotesize,>=Stealth,every node/.style={inner sep=1.5pt},v/.style={circle,draw=muted,minimum size=.42cm,inner sep=0pt}]
\node[v] (s) at (0,0) {$s$}; \node[v] (x) at (1.75,.62) {}; \node[v] (y) at (1.75,-.62) {}; \node[v] (t) at (3.5,0) {$t$};
\draw[->] (s)--node[above,sloped]{$0$} (x); \draw[->] (x)--node[above,sloped]{$1$} (t);
\draw[->] (s)--node[below,sloped]{$1$} (y); \draw[->] (y)--node[below,sloped]{$0$} (t);
\node at (1.75,.98) {route $X$}; \node at (1.75,-.98) {route $Y$};
\node[text=blue,align=left,anchor=west] at (4.0,.62) {coord.\ 2 contains first edges:\\ takes $X$, value $0$};
\node[text=rust,align=left,anchor=west] at (4.0,-.22) {coord.\ 1 contains last edges:\\ takes $Y$, value $0$};
\node[align=left,anchor=west] at (4.0,-.88) {sum $0$, distance $1$};
\end{tikzpicture}
\caption{Both routes from $s$ to $t$ have length $1$. Two coordinates that share the cost of a path
choose different routes, and the network answers $0$. A coordinate that contains whole paths answers
$1$.}
\label{fig:trap}
\end{figure}

In this work we show how to expose such a split. The idea is \emph{duplication}: we offer the same
subproblem twice, with the costs in different places (\cref{fig:trap}). The edge case graph of
\citet{wittig} already offers paths of equal length in this way. We turn the idea into a
quantitative statement for all pure dynamic programs. Coordinates that hold different parts of the
value choose different copies, and the output is too small. Hence, in an accurate network each
coordinate whose contribution to the output is not negligible counts all costs of its subproblem
nearly equally. Our contributions are the following.
\begin{itemize}[nosep,leftmargin=*]
\item We prove that the exact algorithm is contained in the parameters, for \emph{every} pure
  dynamic program with finitely many shared rules and every accurate network with non-negative
  weights and min aggregation (\cref{thm:main}). The result covers shortest paths, Viterbi decoding,
  edit distance, knapsack, matrix chain and parsing, among others.
\item We show how to recover the algorithm from a given network. Two quantities, measured on
  finitely many small instances, certify that the result is exact on inputs of any size
  (\cref{thm:cert}). We verify the main theorems in Lean.
\item We study trained networks on eight problems. All networks that are trained on these instances
  satisfy the conditions of the theorem, and in most cases we recover the exact algorithm also after
  ordinary training.
\end{itemize}

We do not propose a new way to find an algorithm for a known problem. The steps that a program may
take, right and wrong ones, are given with the architecture. Our results are about what is inside
networks that have learnt to use them. Nonetheless, if algorithms can be read out of trained
networks, then networks also become a place to look for new ones, and we return to this in the
conclusions.

\section{Related Work}

\lead{Algorithmic alignment.} \citet{xu20} show that networks learn an algorithm more easily when
their structure matches it, and \citet{dudzik} make the match with dynamic programming precise:
message passing and dynamic programming are instances of the same diagram, over different semirings.
Much work in neural algorithmic reasoning builds on this principle, and studies which architectures
and training signals improve accuracy on larger inputs \citep{neuralexec,xhonneux,ibarz,dar,bohde}.
These results say that a network \emph{can} express the algorithm. We study the converse, that is,
what a network must contain once it is accurate.

\lead{Guarantees on generalisation.} Networks that are perfect on small graphs can fail on large
ones \citep{yehudai}. \citet{nerem} prove that this does not happen for Bellman--Ford if a
min-aggregation network reaches a small loss, with a sparsity penalty, on a few path graphs.
\citet{wittig} extend this to a differentiable penalty, and give general conditions under which a
finite training set suffices to approximate an algorithm on inputs of any size. These works are the
closest to ours, and we share with them the finding that finitely many instances can control all
sizes. There are three differences. First, their guarantee is that the \emph{network} approximates
the algorithm, and is exact only at the minimum of the loss \citep{nerem}, whereas we show that an
approximate network already \emph{contains} an exact algorithm. Second, for Bellman--Ford a single
coordinate is either enforced by the penalty or assumed, whereas we allow any hidden dimension and
use no penalty. We therefore prove a statement in the spirit of the conjecture of \citet{wittig},
for all pure dynamic programs. Third, they allow weights of any sign and ReLU activations, and we
need non-negative weights, so that their conjecture as stated remains open. In a different
direction, \citet{qharabagh} prove that graph algorithms can be executed exactly by networks that
are trained on the local instructions of a node, in the regime of the neural tangent kernel. There
the instructions are the training data. Here only the final answer is supervised, and the rules have
to be found in the weights.

\lead{Extracting programs from networks.} \citet{tena22,tena23} extract Datalog programs from graph
networks with non-negative weights. Their programs are Boolean and equivalent to the network. In our
case the program is numerical and differs from the network: it is exact where the network is only
approximate. \citet{papazov} extract discrete controllers from recurrent models trained on execution
traces, and prove afterwards, for each controller, that it is correct. Weighted automata have been
extracted from recurrent networks without a guarantee of exactness \citep{okudono}, and
\citet{minar} locate circuits in trained graph networks empirically. We prove in advance that the
extraction succeeds, for a whole class of algorithms.

\lead{Tropical algebra.} Dynamic programs are computations over the tropical semiring, with $\min$
as addition and $+$ as multiplication. \citet{esann} show that networks with sum aggregation can
approximate reachability and shortest paths to any precision, and other works build tropical
operations into the architecture \citep{tropatt,ltdp}. \citet{js20} show that the constants of a
tropical circuit that approximates an optimisation problem can be deleted, for inputs of a fixed
size. We remove rules as well as constants from a trained network, and obtain one program for all
sizes.

\section{Dynamic Programming and Graph Networks}\label{sec:setting}

\lead{Dynamic programming.} A dynamic programming algorithm breaks a problem down into subproblems,
solves each of them once, and builds the solution from these. Let $S_v$ be the solution of
subproblem $v$. We consider recursions of the form
\begin{equation}\label{eq:dp}
S_v=\min_{o\in\mathcal O(v)}\Bigl(\mathrm{cost}(o)+\sum_{i=1}^{r}S_{u_i}\Bigr),
\end{equation}
where each \emph{option} $o\in\mathcal O(v)$ is one way to solve $v$ from other subproblems
$u_1,\dots,u_r$. For shortest paths this is the Bellman--Ford algorithm. A subproblem is a node $v$
at a given iteration, and the options are to start, if $v$ is the source, to stay at $v$, or to come
from a neighbour $u\in\mathcal N(v)$ at cost $w_{uv}$. Here $r\le1$. In matrix chain multiplication
or in sorting by merging an option combines $r=2$ subproblems, the left and the right part.

Options come in finitely many kinds, which we call \emph{actions} and denote by $a$. In general,
some actions are correct and others are not, such as jumping to a node that is not a neighbour. Each
option carries a vector of features $\mathbf x_o\in\R^q$. A correct action should add some of these
features to the cost, such as the weight of the edge, and ignore the others.

\begin{definition}[Relevant costs]\label{def:relevant}
A feature is \emph{relevant} for a correct action if the action should add it to the cost, and
\emph{irrelevant} otherwise. The relevant costs of a solution are the values of the relevant
features of all options that it uses.
\end{definition}

We write $S$ for the value of \eqref{eq:dp} when only correct actions are used and each adds its
relevant features, with $S=+\infty$ if there is no solution. This covers all \emph{pure} dynamic
programs with finitely many shared rules, where pure means that the algorithm only adds costs and
takes minima. Maxima are included by changing signs. The number of subproblems may grow with the
input in any way. Algorithms that branch on comparisons, such as greedy ones, are outside.

\lead{Graph networks.} Let $\mathbf h_v\in\R^d$ be the representation of $v$, where $d$ is the
hidden dimension, and let $h_{v,j}$ be its $j$-th coordinate. A graph network updates the
representations by
\[
\mathbf h_v^{(t+1)}=\phi\Bigl(\mathbf h_v^{(t)},\;\bigoplus_{u\in\mathcal N(v)}\psi\bigl(\mathbf h_v^{(t)},\mathbf h_u^{(t)},\mathbf x_{uv}\bigr)\Bigr),
\]
where $\mathbf x_{uv}$ are the features of the edge and $\bigoplus$ is a permutation-invariant
aggregator. We study networks with min aggregation and linear messages, where the previous
representation of $v$ is aggregated together with the messages:
\[
\mathbf h_v^{(t+1)}=\min\Bigl(\mathbf U\mathbf h_v^{(t)}+\mathbf p,\;\bigl\{\mathbf W\mathbf h_u^{(t)}+\mathbf B\mathbf x_{uv}+\mathbf b\bigr\}_{u\in\mathcal N(v)}\Bigr).
\]
This is message passing on the input graph, where $v$ also receives a message from itself. In the
language of dynamic programming, $v$ has one option for each neighbour $u$, and one more option,
which is to keep its representation. These options belong to two actions, \emph{come from a
neighbour}, with weights $\mathbf W,\mathbf B,\mathbf b$, and \emph{stay}, with weights $\mathbf
U,\mathbf p$. For a general recursion \eqref{eq:dp} the same network is
\begin{equation}\label{eq:net}
\mathbf h_v=\min_{o\in\mathcal O(v)}\Bigl(\sum_{i=1}^{r}\mathbf W_{a,i}\mathbf h_{u_i}+\mathbf B_a\mathbf x_o+\mathbf b_a\Bigr),
\end{equation}
where $a$ is the action of the option $o$, and $\mathbf W_{a,i}$ is the matrix that reads its $i$-th
subproblem. All our results also hold with several messages per action. When every option reads at
most one subproblem, \eqref{eq:net} is ordinary message passing on the graph of the subproblems,
with one set of weights for each type of edge. For shortest paths and reachability this is the input
graph, and for Viterbi decoding it is a layered graph, with one node for each time step and state.
Only when an option combines $r=2$ subproblems, as in matrix chain multiplication, does a message
read two nodes.

The parameters, as in standard graph learning, are shared by all subproblems, and the output is
decoded from $\mathbf h_v$ by a message of the same kind, for example a linear map. Additionally,
for our purposes, we impose the following constraint on the weight maps:
\begin{equation*}
\mathbf W_{a,i}\ge0,\qquad\mathbf B_a\ge0\qquad\text{for all }a\text{ and }i,
\end{equation*}
that is, $\mathbf W$ and $\mathbf B$ need to be non-negative, also in the decoder, while the bias
$\mathbf b$ may have any sign.

\lead{Programs.} The network is not told which actions are correct, nor which features are relevant.
After training, its messages contain real coefficients, for example
\[
h_{v,1}\leftarrow1.05\,h_{u,1}+0.02\,h_{u,2}+0.98\,w_{uv}+0.1 .
\]
A \emph{program} keeps only the structure of such a message: which coordinate it reads, and which
features it adds. Every coefficient becomes either $1$ or $0$, and the constants disappear. In the
example this gives $h_{v,1}\leftarrow h_{u,1}+w_{uv}$, which is the step of Bellman--Ford. A program
is thus a set of rules
\begin{equation}\label{eq:rule}
h_{v,j}\leftarrow\sum_{i=1}^{r}h_{u_i,j_i}+\sum_{f\in F}x_{o,f},
\end{equation}
each given by an action, a coordinate $j$, \emph{one} coordinate $j_i$ for each subproblem, and a
set $F$ of features to add. The program takes the minimum over all its rules and all options. For
shortest paths, Bellman--Ford is the program with one coordinate and three rules, one for each
correct action. A program is \emph{exact} if it returns $S$ on all instances.

\section{Accurate Networks Contain Exact Algorithms}\label{sec:hide}

We now focus on our main question: \emph{if a network is accurate, does it contain the exact
algorithm?} At first sight the answer might be no. The hidden representations have $d$ coordinates,
and the algorithm may be split among them \citep{wittig}, so that the output is right and yet no
coordinate computes anything meaningful. We first give an example of such a network. Then we show
that a simple change of the input, which we call \emph{duplication}, exposes every split that is not
negligible. This leads to \cref{thm:main}: a network that is accurate on finitely many instances
contains a program that is exact on all instances.

Throughout, we use the following notion of accuracy.

\begin{definition}[$\eps$-accurate network]\label{def:accurate}
Let $\eps\ge0$. A network with output $y$ is \emph{$\eps$-accurate} on an instance if
\[
\begin{cases}
|y-S|\le\eps & \text{if there is a solution},\\
y\ge1-\eps & \text{if there is none }(S=+\infty).
\end{cases}
\]
\end{definition}

Without a solution the output only has to be large, that is, at least $1$ up to the same error. The
number $\eps$ is measured on a given network, and is not used in training.

\lead{A network that splits the algorithm.} Consider the following network. It has hidden dimension
$2$, starts from $\mathbf h_s=(0,0)$ at the source and $+\infty$ elsewhere, and iterates
\[
\begin{aligned}
h_{v,1}&\leftarrow\min\bigl(h_{v,1},\;\min_{u\in\mathcal N(v)}(h_{u,2}+w_{uv})\bigr),\\
h_{v,2}&\leftarrow\min\bigl(h_{v,2},\;\min_{u\in\mathcal N(v)}h_{u,1}\bigr),
\end{aligned}
\]
with decoded output $y_v=h_{v,1}+h_{v,2}$. Consider a path from $s$ to $v$ with edge weights
$w_1,\dots,w_\ell$. The two coordinates take turns in adding the weights, and at the end of the path
\[
y_v=\underbrace{w_\ell+w_{\ell-2}+\dots}_{h_{v,1}}+\underbrace{w_{\ell-1}+w_{\ell-3}+\dots}_{h_{v,2}}=\sum_{i=1}^{\ell}w_i .
\]
The output is the length of the path, and yet neither coordinate contains it, since each one
contains only every second edge. If all weights are $1$, the network even executes breadth-first
search without errors on every graph: a node at distance $\ell$ has
$y_v=\lceil\ell/2\rceil+\lfloor\ell/2\rfloor=\ell$. However, a program that reads only one of the
coordinates returns about half of the distance.

\lead{Duplication.} The same network fails as soon as it has to choose between two routes. In
\cref{fig:trap} the routes $X$ and $Y$ have weights $(0,1)$ and $(1,0)$, and both have length $1$.
The first coordinate at $t$ contains only the last edge, so it chooses $Y$, where this edge has
weight $0$. The second one contains only the first edge, so it chooses $X$. The output is
$y_t=0+0=0$, the length of a route that does not exist. The reason is that, under a component-wise
minimum, each coordinate chooses its own route. If $h_1^k$ and $h_2^k$ are the values of the two
coordinates on route $k$, the network returns the left-hand side of
\[
\min_k h_1^k+\min_k h_2^k\;\le\;\min_k\,(h_1^k+h_2^k),
\]
whereas the correct answer is the right-hand side. \citet{wittig} build their edge case graph on the
same observation, and conjecture that it removes the need for a single coordinate.

We turn this into a test for any network. Take an instance where all costs are $1$, and choose a
subproblem $v$ and two costs $x$ and $x'$ in its solution. Then \emph{offer $v$ twice}: the two
copies are identical, except that $x=0$ in the first one and $x'=0$ in the second one. Both copies
cost one less than before, so the correct answer does not depend on the choice. But a coordinate
that contains $x$ and not $x'$ chooses the first copy, where $x=0$, and a coordinate that contains
$x'$ and not $x$ chooses the second one, where $x'=0$. If the network splits $x$ and $x'$ in this
way, its output misses both costs, whereas every solution misses only one of them. The output is
therefore too small. Only a coordinate that contains $x$ and $x'$ in equal parts can be right.

We now formalise this observation. Let $\pi$ be a correct solution of some dynamic programming
problem, for example a path in shortest paths, with $n$ relevant costs (\cref{def:relevant}).
Consider the instance in which $\pi$ is the only solution and all costs are $1$, so that $S=n$. Here
the minimum in each coordinate is achieved by one of the messages. Along these messages there is no
minimum left, only sums and products with the weights, so the output is an affine function of the
costs of $\pi$:
\[
y=\beta+\sum_{x\in\pi}A(x)\,x,\qquad A(x)\ge0 .
\]
The coefficient $A(x)$ tells how much of the cost $x$ the output contains. It is non-negative
because it is made of sums and products of entries of $\mathbf W$ and $\mathbf B$. If $x$ belongs to
the solution of a subproblem $v$, it reaches the output through the coordinates of $v$, and we write
\[
A(x)=\sum_jA_j(x),
\]
where $A_j(x)\ge0$ is the part that goes through $h_{v,j}$. For example, take the network that
splits the algorithm, and let $v$ be the last node of a path. The last edge has $A_1=1$ and $A_2=0$,
and the edge before it has $A_1=0$ and $A_2=1$. The total is $1$ for both, although neither
coordinate contains both edges.

Now assume that the network is $\eps$-accurate (\cref{def:accurate}) on this instance and on the
following two variants of it.
\begin{enumerate}[nosep,leftmargin=*]
\item \emph{Raise} a relevant cost $x'$ to $2$. The target becomes $n+1$, hence
\[
A(x')\ge1-2\eps .
\]
\item \emph{Duplicate} $v$, with $x=0$ in the first copy and $x'=0$ in the second. The target
  becomes $n-1$. Suppose that coordinate $j$ used the first copy, and all other coordinates the
  second. In the first copy $x=0$, so coordinate $j$ would lose $A_j(x)$. In the second copy $x'=0$,
  so every other coordinate $i$ would lose $A_i(x')$, and together they would lose $\sum_{i\ne
  j}A_i(x')=A(x')-A_j(x')$. Since the network is $\eps$-accurate, its output on the original
  instance is at most $n+\eps$, and it would now be at most
\[
n+\eps-A_j(x)-\bigl(A(x')-A_j(x')\bigr).
\]
The network takes the minimum in each coordinate, and its weights are non-negative, so its real
output is not larger than this. Moreover, the target is $n-1$ and the network is $\eps$-accurate on
this instance too, so its real output is at least $n-1-\eps$. Putting the two bounds together, we
get
\[
n-1-\eps\le n+\eps-A_j(x)-\bigl(A(x')-A_j(x')\bigr).
\]
\end{enumerate}
Inserting $A(x')\ge1-2\eps$ from the first variant, we conclude that for all relevant costs $x,x'$
in the solution of $v$
\begin{equation}\label{eq:flat}
A_j(x)\le A_j(x')+4\eps .
\end{equation}
Hence there are only two cases for a coordinate $j$. If $A_j(x)$ is close to $0$ for one relevant
cost, then it is close to $0$ for all of them, and the coordinate contributes almost nothing to the
output. Otherwise $A_j(x)$ is nearly the same number $\lambda_j$ for all relevant costs $x$ in the
solution of $v$, and their part of the output that goes through $h_{v,j}$ is
\[
\sum_xA_j(x)\,x\;\approx\;\lambda_j\sum_xx=\lambda_jS_v .
\]
Up to a constant, the coordinate then holds the value $S_v$, rescaled by $\lambda_j$. Several
coordinates may do so, each with its own $\lambda_j$. In this case the network contains several
copies of the algorithm, but none of them is only a part of it. A formal proof of \eqref{eq:flat} is
given in \cref{lem:facts} (\cref{app:mix}).

This leads us to our main contribution, \cref{thm:main}.

\begin{theorem}\label{thm:main}
Let $\mathcal A$ be a finite set of actions, $\mathcal F$ a finite set of features, and $d$ a hidden
dimension. There exist a finite set $\mathcal I$ of instances and a tolerance $\eps_0>0$ such that
every network \eqref{eq:net} with non-negative weights that is $\eps_0$-accurate on $\mathcal I$
contains a program that is exact on all instances.
\end{theorem}

Here ``contains'' means that the rules of the program can be read from the weights, by following one
coordinate at a time and rounding its coefficients to $0$ or $1$. The same $\mathcal I$ and $\eps_0$
work for every such network, whatever its learnt parameters are.

\lead{Proof sketch.} Let $\pi$ be a correct solution in $\mathcal I$. We read rules along $\pi$,
starting from the output.
\begin{enumerate}[nosep,leftmargin=*]
\item \emph{Start.} The total coefficient of a relevant cost is close to $1$ and is divided among
  $d$ coordinates, so one of them has a coefficient of about $1/d$ or more. By \eqref{eq:flat} this
  coordinate has nearly the same coefficient for all relevant costs.
\item \emph{Descend.} The message of this coordinate reads the next subproblem through $d$
  coordinates, and again one of them keeps at least a share $1/d$. We follow it. After $t$ steps the
  coefficient is still of order $d^{-t}$.
\item \emph{Round.} The total coefficient of an irrelevant cost is at most $2\eps_0$, since lowering
  this cost to $0$ does not change the target. For small $\eps_0$ this is far below $d^{-t}$, so
  rounding keeps exactly the relevant costs.
\item \emph{No action is wrong.} If a solution uses a wrong action, its instance has no correct
  solution, and the output is large. We never read rules from it.
\item \emph{No rule is missing.} There are finitely many sets of rules, and for each set that cannot
  carry out some correct solution, $\mathcal I$ contains one such solution. But we have read rules
  along all correct solutions in $\mathcal I$, so our program can carry them out. Hence it can carry
  out every correct solution.
\end{enumerate}
The full proof is in \cref{app:mix}, and the theorem is checked in Lean (\cref{app:lean}).

The consequence of \cref{thm:main} is that a network that is accurate on $\mathcal I$ is guaranteed
to have the correct algorithm encoded in its parameters. This holds even if the network itself fails
on large inputs, where the constants $\mathbf b$ and the small errors in its coefficients add up
over many steps. The program has neither, and is exact.

The proof uses that the weights are non-negative, but we do not claim that this is necessary for the
result. Networks with negative weights are in any case more expressive than pure dynamic programs.
With a single negative weight, a network of polynomial size can compute minimum spanning trees
exactly, by subtracting \citep{fgk,jukna}, whereas no pure dynamic program of polynomial size exists
for this problem \citep{js19}. We discuss this example in \cref{app:mst}.

\section{Recovering the Algorithm}\label{sec:recover}

\cref{thm:main} guarantees that an accurate network contains the algorithm. We now show how to
extract it from a given network, and how to certify that the result is exact. The tolerance $\eps_0$
is of little use here, because the instances in $\mathcal I$ may be large, and the tolerance
decreases exponentially with their height. Instead, we write down explicit instances, which we call
\emph{probes}, and measure the given network on them.

\begin{table}[t]
\caption{The probes. There is one group for every solution of height at most $H$. For a correct
solution, $n$ is the number of relevant costs.}
\label{tab:probes}
\centering\small
\setlength{\tabcolsep}{4pt}
\begin{tabular}{llr}
\toprule
& costs & target\\
\midrule
base & all $1$ & $n$\\
zero & all $0$ & $0$\\
raised & one relevant cost is $2$ & $n+1$\\
irrelevant & one irrelevant cost is $0$ & $n$\\
duplicated & a subproblem is offered twice, with & \\
& a different relevant cost $0$ in each copy & $n-1$\\
wrong action & all $0$, some action is wrong & $+\infty$\\
\bottomrule
\end{tabular}
\end{table}

\lead{Probes.} In \cref{sec:hide} we took a correct solution $\pi$ and modified its instance in two
ways. The probes do the same for all small solutions, correct or not. In general, a solution is a
tree of actions: the action used for the problem itself, and below it the solutions of its
subproblems. For shortest paths it is a path, for Viterbi decoding a sequence of states, and for
matrix chain multiplication a binary tree that gives the order of the products. The height of a
solution is the number of actions on its longest branch. We fix a height $H$, and for every solution
of height at most $H$ we build the instance in which it is the only solution, together with the
variants in \cref{tab:probes}. \cref{thm:cert} will show that $H=2$ is enough, regardless of the
size of the instances on which the program is used. In our experiments we take $H$ between $3$ and
$5$, which makes the test stricter. Each variant tests one property. Raising a relevant cost tests
that it is counted, lowering an irrelevant cost tests that it is ignored, and duplicating a
subproblem tests that the value is not split. If the solution uses a wrong action, the output must
be large.

\lead{Measuring the network.} We measure two quantities. The first is $\eps$, the largest error of
the network on the probes (\cref{def:accurate}). The second quantity, $c$, measures how clearly the
rules can be read. As in the proof of \cref{thm:main}, we start from the output and follow a single
coordinate at each subproblem, namely the one that carries the largest coefficient of a cost. Let
$g_v(x)$ be the part of the coefficient of a cost $x$ that goes through the coordinates followed
from the output down to $v$. We define
\[
c=\min_v\max_xg_v(x),
\]
where $v$ ranges over all subproblems of the probes with some cost to add. For example, if on a path
with two edges the coordinate that we follow has half of the coefficient at the last node, and half
of that at the node before, then $c=\min(\frac12,\frac14)=\frac14$. The main idea here is that if
$c$ is well above $\eps$, relevant costs can be told apart from irrelevant ones at every subproblem.

\cref{alg:extract} (\cref{app:mix}) computes both quantities and decodes the rules from the network.
Each rule consists of an action and the features that it adds, so that the program has a single
coordinate. It can be seen as a sensitivity analysis: the coefficient of a cost is the derivative of
the output with respect to it, and the algorithm computes it with a backward pass through the
unrolled network. In addition, it follows a single coordinate at each step, from which the rules are
read. It considers only the solutions without wrong actions. They can be recognised from the output
of the network when all costs are $0$, which is at most $\eps$ for a correct solution and at least
$1-\eps$ if some action is wrong. We use the threshold $\frac12$, which lies between the two for
every $\eps<\frac12$. Note that the targets of the probes are used only to measure $\eps$, whereas
actions and features are read from the network. We can now state when the result is exact.

\begin{theorem}\label{thm:cert}
Let $\eps$ and $c$ be measured on a network \eqref{eq:net} with non-negative weights, on the probes
of height at most $H\ge2$. If $\eps<\frac14$ and $6\eps<c$, then the program returned by
\cref{alg:extract} is exact on all instances, of any size and with any costs.
\end{theorem}

Hence, two quantities measured on finitely many small instances guarantee exact answers on all
instances.

\lead{Proof sketch.} A program can be wrong in three ways only (\cref{app:illustrations}), and we
exclude each of them.
\begin{enumerate}[nosep,leftmargin=*]
\item \emph{The features are right.} At each subproblem with some cost to add, there is a cost with
  a coefficient of at least $c>6\eps$. This cost is relevant, since the coefficient of an irrelevant
  cost is at most $2\eps$. By \eqref{eq:flat}, every other relevant cost has a coefficient of at
  least $c-4\eps>2\eps$. The threshold $2\eps$ thus separates relevant from irrelevant costs.
\item \emph{No action is wrong.} A solution with a wrong action has output at least $1-\eps>\frac12$
  when all costs are $0$, and is never considered.
\item \emph{No action is missing.} Every correct action appears in some correct solution of height
  at most $2\le H$.
\end{enumerate}
The full proof is in \cref{app:mix}, and the theorem is checked in Lean (\cref{app:lean}).

To measure $c$ we have to ``backpropagate'' through the coordinates. We can avoid this, at the price
of requiring a smaller error $\eps$.

\begin{corollary}\label{cor:explicit}
Let a network \eqref{eq:net} with non-negative weights and hidden dimension $d$ have error
$\eps<1/(12d^2)$ on the probes of height at most $2$. Then the program returned by
\cref{alg:extract} with $H=2$ is exact on all instances.
\end{corollary}

The proof, in \cref{app:mix}, shows that $c$ cannot be too small if $\eps$ satisfies this bound. In
contrast to \cref{thm:main}, here both the instances and the tolerance are explicit. On the other
hand, the corollary gives us the algorithm, but it does not tell in which coordinates of the network
it is stored. The two results therefore complement each other.

\section{Experiments}\label{sec:exp}

\cref{thm:main,thm:cert} hold for networks that are accurate on small instances. In this section we
study whether trained networks satisfy this hypothesis, and whether the algorithm is also found
after ordinary training and on large instances, where we have no guarantee.

\subsection{Experimental Setup}\label{sec:setup}

\lead{Problems.} We consider eight problems. Six of them, namely Viterbi decoding, string alignment,
matrix chain multiplication, sorting by merging, knapsack and weighted parsing, are used to study
whether trained networks contain the algorithm. The other two, shortest paths and breadth-first
search (BFS), are problems on graphs, and the standard benchmarks for generalisation to larger
inputs \citep{neuralexec,nerem}. We use them, together with Viterbi decoding, to study what happens
to the networks when the size grows. The input gives the subproblems and the features of their
options, as edge weights are given for shortest paths. The network has to find out which actions are
correct and which features are relevant. To make this non-trivial, we add ten \emph{irrelevant
features} with random values to each option, and \emph{wrong actions}, such as one that uses the
left part of a product twice.

\lead{Training.} Only the final value is supervised. We minimise the pseudo-Huber loss
$\sqrt{1+(e/\delta)^2}-1$ with $\delta=0.1$, a smooth version of the absolute value of the error
$e$, averaged over the instances. During training we replace the minimum by a smooth approximation,
so that gradients reach all messages. The hyperparameters are in \cref{app:exp}.

\lead{Evaluation.} After training we use the exact minimum. On networks trained on the probes we
measure $c$ and $\eps=\lVert\mathbf e\rVert_\infty$, where $\mathbf e$ is the vector of the errors
on all probes, and apply \cref{thm:cert}. In all other cases we search for the program with the help
of 200 labelled examples (\cref{app:search}). The examples are at most twice as large as the
training instances. A procedure that knows the algorithm then decides whether the result is exact
for all non-negative costs, and in the case of graphs for up to 16384 nodes (\cref{app:judge}).

\subsection{Results}\label{sec:results}

\begin{table}[t]
\caption{Networks with an exact program, after training on the probes, after ordinary training, and
without training. \emph{Clean}: only correct actions and relevant features. \emph{+F}: ten
irrelevant features. \emph{+A}: wrong actions as well. Hidden dimensions and seeds are in
\cref{tab:hyper}. ${}^\ast$Same probes as knapsack, and hence the same networks, since the actions
have the same form.}
\label{tab:ordinary}
\centering\small
\setlength{\tabcolsep}{2.6pt}
\begin{tabular}{lcrrrrrr}
\toprule
& probes & \multicolumn{3}{c}{ordinary training} & \multicolumn{3}{c}{untrained}\\
& +A & clean & +F & +A & clean & +F & +A\\
\midrule
Viterbi & 40/40 & 20/20 & 20/20 & 19/20 & 39/200 & 0 & 0\\
alignment & 40/40 & 20/20 & 20/20 & 20/20 & 134/200 & 0 & 0\\
matrix chain & 40/40 & 20/20 & 20/20 & 20/20 & 182/200 & 0 & 0\\
sorting & 40/40 & 20/20 & 20/20 & 20/20 & 81/200 & 0 & 0\\
knapsack & 40/40 & 20/20 & 20/20 & 14/20 & 10/200 & 0 & 0\\
parsing & 40/40 & 20/20 & 20/20 & 20/20 & 148/200 & 0 & 0\\
shortest paths & 40/40${}^\ast$ & 40/40 & 40/40 & 40/40 & 0/200 & 0 & 0\\
BFS & 40/40${}^\ast$ & 37/40 & 35/40 & 27/40 & 11/200 & 0 & 0\\
\bottomrule
\end{tabular}
\end{table}

\lead{Training on the probes.} \cref{thm:cert} tells what follows if $\eps$ and $c$ satisfy two
conditions, but it does not say that training reaches a network that satisfies them. Hence, we first
study whether this happens in practice. \cref{tab:ordinary} outlines the results. The conditions
hold for all 240 networks, for every problem and every hidden dimension, although irrelevant
features and wrong actions are offered. By \cref{thm:cert}, the programs that we read from these
networks are exact on instances of any size, whereas the solutions in the probes have height at most
$5$. We stress that this is not an empirical statement about generalisation, but a consequence of
two quantities that we measure on small instances.

The conditions are also satisfied with a wide margin. The ratio $6\eps/c$, which must be below $1$,
is at most $0.14$. Moreover, for 193 of the 240 networks $\eps$ is even below the bound of
\cref{cor:explicit}, which has to cover the worst network of hidden dimension $d$. This shows that
the bound is not only of theoretical interest, since standard gradient-based training reaches it.

Finally, sharing a value among coordinates is not an artificial case. In 41 networks the coordinates
that we follow carry less than half of the coefficient of some cost, and in the worst case only
$4\%$, while the rest goes through other coordinates. This is the situation of \cref{sec:hide}, and
it is the reason why a single coordinate cannot be taken for granted. As \eqref{eq:flat} predicts,
even a coordinate with a small share holds the whole value up to a scale, so that one is enough to
read the algorithm.

\begin{figure}[t]
\centering
\includegraphics[width=.62\linewidth]{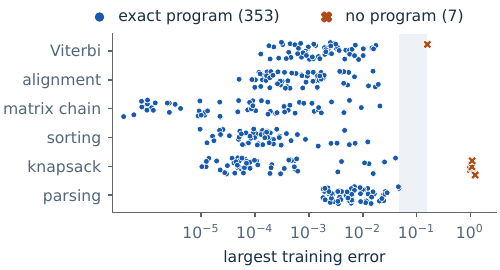}
\caption{Ordinary training: largest error on the training instances, for all 360 networks. No
network lies in the grey band.}
\label{fig:error}
\end{figure}

\lead{Ordinary training.} The probes contain duplicated subproblems, which are the key to our
proofs. In practice, networks are trained on random instances, where nothing guarantees that such
subproblems occur. The second question is therefore whether accurate networks contain the algorithm
also outside of the hypotheses of our theorems. Hence, we train networks on random instances with at
most four steps or items.

\cref{tab:ordinary} shows that we recover an exact program from 353 of 360 networks for the six
dynamic programs. \cref{fig:error} relates this to the accuracy of the networks. The seven networks
without a program are exactly those that fit the training data worst. Their largest training error
is at least $0.157$, while it is at most $0.048$ for all networks with an exact program, and no
network lies in between. In other words, for these six problems we find the exact algorithm whenever
a network is accurate on its training instances. This is the behaviour that \cref{thm:main}
describes for the instances in $\mathcal I$, and it suggests that small random instances are often
enough to exclude a split. The failures are consistent with this picture. Six of the seven networks
did not learn knapsack. They use a wrong action, for instance one that takes an item without using
any capacity, so that there is no correct algorithm to be found. In this case the search returns
nothing, and not a wrong program.

One may ask whether it is the search, and not the training, that finds the algorithm. As a control,
we apply the same search to networks that were not trained (\cref{tab:ordinary}, right). If only
correct actions and relevant features are offered, it often succeeds, since there are few ways to be
wrong. As soon as there are irrelevant features, it fails on all 3200 networks. We note that the 200
examples alone would be enough to find the program, since there are few candidates. However, the
search rarely needs them: if we keep all rules that we read from a network, without any example, the
program is exact for 349 of the 360 networks. The information on which rules are correct is thus in
the learnt parameters.

\begin{figure}[t]
\centering
\includegraphics[width=.66\linewidth]{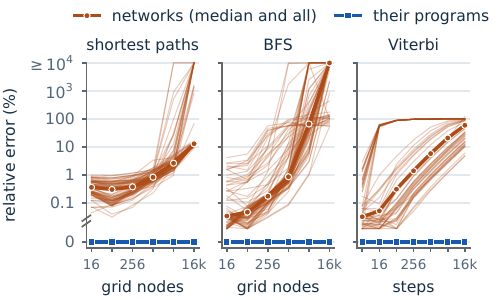}
\caption{Networks trained on small instances, and the programs that we read from them, on instances
of growing size. Left and centre: trained on graphs with at most 16 nodes, tested on grids. Right:
trained on at most 3 steps. Thin lines are single networks. The programs return the correct value
everywhere.}
\label{fig:grids}
\end{figure}

\lead{Large instances.} According to \cref{thm:main}, a network can contain the exact algorithm and
nevertheless fail on large inputs. \cref{fig:grids} shows this difference directly. The networks for
shortest paths and BFS are trained on graphs with at most 16 nodes and tested on grids, where the
number of steps grows with the size. Up to about 1000 nodes their median error is below $1\%$. With
16384 nodes the algorithm needs more than 250 steps, and the error of many networks exceeds $100\%$.
Contrastingly, the programs that we read from the same networks are exact on all graphs of this size
(\cref{app:large}). If we judged these networks by their accuracy on large inputs, as is usual, we
would conclude that they have not learnt the algorithm. Their parameters show that they have.

Moreover, Viterbi decoding shows a second reason why networks fail, besides small errors that
accumulate. Networks that were trained with wrong actions exclude them by adding a constant, which
is enough on short sequences but not on long ones. With 16 steps their error is already above
$50\%$. Again, the decoded program does not contain the wrong actions, and is exact for every
length.

For BFS, 8 of 80 networks give no program without wrong actions, although their average error on
small graphs is below $1\%$. This is consistent with \cref{sec:hide}. Since all edges have the same
weight, a subproblem cannot be offered twice with the costs in different places, and hence a network
can be right without counting every edge. \cref{app:large} shows this for all 8 networks.

Finally, we obtain similar results on three tasks of the CLRS-30 benchmark \citep{clrs}, where 114
of 120 networks contain an exact program (\cref{app:large}). \cref{app:example} shows the weights of
a trained network next to the rules that we read from them.

\section{Conclusions}\label{sec:conclusions}

We asked whether a network that executes an algorithm approximately contains it exactly. For pure
dynamic programs and networks with non-negative weights and min aggregation the answer is yes,
provided that the network is accurate on finitely many instances. The key is duplication, which
exposes coordinates that share the work. The algorithm can then be read from the parameters and
certified for inputs of any size. We believe that this changes what it means to generalise. A
network may fail on large inputs although it has found the right algorithm, and it may be accurate
on many inputs without having found it.

\lead{Limitations.} Non-negative weights are our strongest assumption. They exclude MLPs with ReLU
activations and weights of any sign. Our proofs rely on this assumption, although we do not claim
that it is necessary. It did not make training harder in our experiments (\cref{app:exp}). Moreover,
our results are restricted to pure dynamic programs, and the actions are given with the
architecture, so that training selects among them and does not invent new ones. Finally, the
theorems do not say that training reaches an accurate network.

\lead{Towards algorithm discovery.} In our experiments the algorithm was known in advance, and we
used it to choose the actions and to build the probes. For a new problem this is not possible.
However, recovery after ordinary training needs only labelled examples, which can be computed by
exhaustive search on small instances. The result is a short program, which can be tested further and
then proved correct by hand. We therefore conjecture that training followed by extraction can serve
as a mechanism to discover new algorithms. What is missing is a problem for which no good dynamic
program is known, together with a set of actions that is rich enough to contain one. We leave this
for future work.

\bibliography{references}

@inproceedings{dudzik,title={Graph Neural Networks are Dynamic Programmers},author={Dudzik, Andrew and Veli{\v{c}}kovi{\'c}, Petar},booktitle={Advances in Neural Information Processing Systems},year={2022}}

@inproceedings{xu20,title={What Can Neural Networks Reason About?},author={Xu, Keyulu and Li, Jingling and Zhang, Mozhi and Du, Simon S. and Kawarabayashi, Ken-ichi and Jegelka, Stefanie},booktitle={International Conference on Learning Representations},year={2020}}

@inproceedings{nerem,title={Graph neural networks extrapolate out-of-distribution for shortest paths},author={Nerem, Robert R. and Chen, Samantha and Dasgupta, Sanjoy and Wang, Yusu},booktitle={Conference on Learning Theory},year={2026}}

@inproceedings{wittig,title={Which Algorithms Can Graph Neural Networks Learn?},author={Wittig, Solveig and Vasileiou, Antonis and Nerem, Robert R. and Stoll, Timo and Geerts, Floris and Wang, Yusu and Morris, Christopher},booktitle={International Conference on Machine Learning},note={arXiv:2602.13106},year={2026}}

@article{qharabagh,title={Learning to Execute Graph Algorithms Exactly with Graph Neural Networks},author={Fetrat Qharabagh, Muhammad and Back de Luca, Artur and Giapitzakis, George and Fountoulakis, Kimon},journal={arXiv:2601.23207},year={2026}}

@inproceedings{esann,title={A Tropical View of Graph Neural Networks},author={Landolfi, Francesco and Bacciu, Davide and Numeroso, Danilo},booktitle={European Symposium on Artificial Neural Networks},year={2023}}

@inproceedings{tropatt,title={Tropical Attention: Neural Algorithmic Reasoning for Combinatorial Algorithms},author={Hashemi, Baran and Pasque, Kurt and Teska, Christopher and Yoshida, Ruriko},booktitle={Advances in Neural Information Processing Systems},year={2025}}

@inproceedings{ltdp,title={Linear Tropical Neural Algorithmic Reasoning},author={He, Jesse and Jenne, Helen and Kvinge, Henry},booktitle={Learning on Graphs Conference, Extended Abstracts},year={2026}}

@article{js19,title={Greedy can beat pure dynamic programming},author={Jukna, Stasys and Seiwert, Hannes},journal={Information Processing Letters},volume={142},year={2019}}

@article{js20,title={Approximation Limitations of Pure Dynamic Programming},author={Jukna, Stasys and Seiwert, Hannes},journal={SIAM Journal on Computing},year={2020}}

@inproceedings{okudono,title={Weighted Automata Extraction from Recurrent Neural Networks via Regression on State Spaces},author={Okudono, Takamasa and Waga, Masaki and Sekiyama, Taro and Hasuo, Ichiro},booktitle={AAAI Conference on Artificial Intelligence},year={2020}}

@inproceedings{clrs,title={The {CLRS} Algorithmic Reasoning Benchmark},author={Veli{\v{c}}kovi{\'c}, Petar and Badia, Adri{\`a} Puigdom{\`e}nech and Budden, David and Pascanu, Razvan and Banino, Andrea and Dashevskiy, Misha and Hadsell, Raia and Blundell, Charles},booktitle={International Conference on Machine Learning},year={2022}}

@inproceedings{ibarz,title={A Generalist Neural Algorithmic Learner},author={Ibarz, Borja and Kurin, Vitaly and Papamakarios, George and Nikiforou, Kyriacos and Bennani, Mehdi and others},booktitle={Learning on Graphs Conference},year={2022}}

@inproceedings{yehudai,title={From Local Structures to Size Generalization in Graph Neural Networks},author={Yehudai, Gilad and Fetaya, Ethan and Meirom, Eli and Chechik, Gal and Maron, Haggai},booktitle={International Conference on Machine Learning},year={2021}}

@inproceedings{tena22,title={Explainable {GNN}-Based Models over Knowledge Graphs},author={Tena Cucala, David and Cuenca Grau, Bernardo and Kostylev, Egor V. and Motik, Boris},booktitle={International Conference on Learning Representations},year={2022}}

@inproceedings{tena23,title={On the Correspondence Between Monotonic Max-Sum {GNN}s and {Datalog}},author={Tena Cucala, David and Cuenca Grau, Bernardo and Motik, Boris and Kostylev, Egor V.},booktitle={International Conference on Principles of Knowledge Representation and Reasoning},year={2023}}

@inproceedings{papazov,title={Differentiable Exact Learning},author={Papazov, Hristo and D'Angelo, Francesco and Flammarion, Nicolas},booktitle={Advances in Neural Information Processing Systems},year={2026}}

@article{valiant,title={Negation Can Be Exponentially Powerful},author={Valiant, Leslie G.},journal={Theoretical Computer Science},volume={12},year={1980}}

@article{fgk,title={Subtraction-Free Complexity, Cluster Transformations, and Spanning Trees},author={Fomin, Sergey and Grigoriev, Dima and Koshevoy, Gleb},journal={Foundations of Computational Mathematics},year={2016}}

@inproceedings{bohde,title={On the {Markov} Property of Neural Algorithmic Reasoning: Analyses and Methods},author={Bohde, Montgomery and Liu, Meng and Saxton, Alexandra and Ji, Shuiwang},booktitle={International Conference on Learning Representations},year={2024}}

@article{minar,title={{MINAR}: Mechanistic Interpretability for Neural Algorithmic Reasoning},author={He, Jesse and Jenne, Helen and Vargas, Max and Brown, Davis and Mishne, Gal and Wang, Yusu and Kvinge, Henry},journal={arXiv:2602.21442},year={2026}}

@article{nar,title={Neural Algorithmic Reasoning},author={Veli{\v{c}}kovi{\'c}, Petar and Blundell, Charles},journal={Patterns},volume={2},number={7},year={2021}}

@inproceedings{neuralexec,title={Neural Execution of Graph Algorithms},author={Veli{\v{c}}kovi{\'c}, Petar and Ying, Rex and Padovano, Matilde and Hadsell, Raia and Blundell, Charles},booktitle={International Conference on Learning Representations},year={2020}}

@inproceedings{xhonneux,title={How to Transfer Algorithmic Reasoning Knowledge to Learn New Algorithms?},author={Xhonneux, Louis-Pascal and Deac, Andreea and Veli{\v{c}}kovi{\'c}, Petar and Tang, Jian},booktitle={Advances in Neural Information Processing Systems},year={2021}}

@inproceedings{dar,title={Dual Algorithmic Reasoning},author={Numeroso, Danilo and Bacciu, Davide and Veli{\v{c}}kovi{\'c}, Petar},booktitle={International Conference on Learning Representations},year={2023}}

@article{jukna,title={Lower Bounds for Tropical Circuits and Dynamic Programs},author={Jukna, Stasys},journal={Theory of Computing Systems},volume={57},pages={160--194},year={2015}}
\bibliographystyle{plainnat}
\newpage\appendix\crefalias{section}{appendix}
\section{Proofs}\label{app:mix}

We first illustrate the two main steps on shortest paths. Then we prove \cref{thm:cert},
\cref{cor:explicit} and finally \cref{thm:main}. All three are checked in Lean (\cref{app:lean}).

\subsection{Two Illustrations}\label{app:illustrations}

\lead{Duplication with numbers.} Consider a path with two edges of weights $x$ and $x'$, and a
network with $d=2$ whose last representation is
\[
h_1=0.8\,x+0.3\,x',\qquad h_2=0.2\,x+0.7\,x',\qquad\text{with output }h_1+h_2=x+x' .
\]
On a single path the network makes no error, and the total coefficients are $A(x)=A(x')=1$. However,
the first coordinate contains mostly $x$ and the second mostly $x'$. Now we offer two routes, one
with $x=0$ and $x'=1$, the other with $x=1$ and $x'=0$:
\begin{center}
\small
\begin{tabular}{lcccc}
\toprule
& $(x,x')$ & $h_1$ & $h_2$ & $h_1+h_2$\\
\midrule
first route & $(0,1)$ & $\mathbf{0.3}$ & $0.7$ & $1$\\
second route & $(1,0)$ & $0.8$ & $\mathbf{0.2}$ & $1$\\
\midrule
network (minimum in each coordinate) & & $0.3$ & $0.2$ & $0.5$\\
\bottomrule
\end{tabular}
\end{center}
Both routes have length $1$, but the network answers $0.5$, because the two coordinates choose
different routes. If both took the second route, the answer would be right. The error comes from the
first coordinate, which takes $0.3$ instead of $0.8$, and it equals $0.8-0.3=A_1(x)-A_1(x')$. A
coordinate with equal coefficients for $x$ and $x'$ causes no error. This is \cref{lem:facts}(c): in
an accurate network the coefficients of a coordinate are nearly equal.

\lead{What can go wrong in a program.} Let the features of an edge be its weight $w$ and an
irrelevant number $z$, and let ``jump'' be a wrong action that goes to any node for free. A program
is a list of actions, each with the features that it adds. It can differ from the correct program in
three ways only. \cref{tab:errors} shows an example of each, with the value on a single edge with
$w=3$ and $z=2$, where the target is $3$. The proof of \cref{thm:cert} excludes the three cases one
by one. What is left is the correct program, which is exact for every size.

\begin{table}[h]
\caption{The three ways in which an extracted program could be wrong, and why they are excluded in
\cref{thm:cert}.}
\label{tab:errors}
\centering\footnotesize
\setlength{\tabcolsep}{2.5pt}
\begin{tabular}{@{}lllcl@{}}
\toprule
Error & Example & & Value & Excluded by\\
\midrule
none (correct program) & start: adds nothing; & neighbour: adds $w$ & $3$ & \\
wrong features & start: adds nothing; & neighbour: adds $w$ and $z$ & $5$ & \cref{lem:facts} and $6\eps<c$\\
wrong action & start: adds nothing; & neighbour: adds $w$;\; jump: adds nothing & $0$ & \cref{lem:sound} and $\eps<\frac14$\\
missing action & start: adds nothing & & $+\infty$ & probes of height $H\ge2$\\
\bottomrule
\end{tabular}
\end{table}

\subsection{Setting and Lemmas}

\lead{Setting.} A \emph{tree of actions} $\pi$ is an action together with one tree for each of its
subproblems. Its height is $1$ if the action has no subproblem, and otherwise $1$ plus the largest
height of a subtree. A tree is \emph{correct} if all its actions are. A cost of $\pi$ is a pair of a
position in the tree and a feature, and it is \emph{relevant} if the action at this position should
add the feature. An instance offers a list of options at every subproblem, each with an action,
features and further subproblems. A tree is a way to solve the instance if it is obtained by
choosing one option at every subproblem that is reached. The target is the least sum of relevant
costs over all correct trees that solve the instance, and $+\infty$ if there is none. For a tree
$\pi$ we consider the instance in which $\pi$ is the only solution, with various costs, and the
instances in which one subproblem of $\pi$ is offered twice.

\lead{Choices.} We need two properties of min aggregation. Fix an instance and choose one message
for every coordinate at every subproblem, and for the output.
\begin{enumerate}[nosep,leftmargin=2.6em]
\item[(P1)] The output of the network is at most the value obtained with these choices.
\item[(P2)] If the instance has only one solution, some choice achieves the output.
\end{enumerate}
Both are clear, because all weights are non-negative, so that a smaller representation gives a
smaller message. The proofs below use nothing else about the aggregation.

With fixed choices the output on the instance of a tree $\pi$ is an affine function of the costs.
For a subproblem $v$ of $\pi$ let $\ell_j\ge0$ be the coefficient with which $h_{v,j}$ enters the
output, and let $\alpha_j(x)\ge0$ be the coefficient of a cost $x$ below $v$ in $h_{v,j}$. Then
$A_j(x)=\ell_j\alpha_j(x)$, and $A(x)=\sum_jA_j(x)$ is the coefficient of $x$ in the output, which
does not depend on $v$.

\begin{lemma}\label{lem:facts}
Let $\eps$ be the largest error on the probes of a correct tree $\pi$ with $n$ relevant costs, and
fix choices that achieve the output when all costs are $1$. Then
\begin{enumerate}[nosep,leftmargin=*]
\item[(a)] $A(x)\ge1-2\eps$ for every relevant cost $x$,
\item[(b)] $A(x)\le2\eps$ for every irrelevant cost $x$,
\item[(c)] $A_j(x)\le A_j(x')+4\eps$ for every subproblem $v$, every coordinate $j$ and all relevant
  costs $x,x'$ below $v$.
\end{enumerate}
\end{lemma}
\begin{proof}
With all costs equal to $1$ the choices give at most $n+\eps$. (a) If $x$ is raised to $2$, the
target is $n+1$, and by (P1) the output is at most $n+\eps+A(x)$. Hence $n+1-\eps\le n+\eps+A(x)$.
(b) If $x$ is lowered to $0$, the target is still $n$, and the output is at most $n+\eps-A(x)$. (c)
Offer $v$ twice, with $x=0$ in the first copy, $x'=0$ in the second, and all other costs $1$. The
target is $n-1$. Let coordinate $j$ of $v$ use its choices in the first copy and all other
coordinates in the second. By (P1) the output is at most $n+\eps-A_j(x)-\sum_{i\ne j}A_i(x')$, so
\[
n-1-\eps\le n+\eps-A_j(x)-A(x')+A_j(x'),
\]
and $A(x')\ge1-2\eps$ gives the claim.
\end{proof}

\begin{lemma}\label{lem:sound}
Let $\eps<\frac12$. Among the trees whose probes have error at most $\eps$, those with output at
most $\frac12$ when all costs are $0$ are exactly the correct ones.
\end{lemma}
\begin{proof}
For a correct tree the target is $0$, so the output is at most $\eps$. For a tree with a wrong
action the target is $+\infty$, so the output is at least $1-\eps$.
\end{proof}

\begin{algorithm}[h]
\caption{Recovering the program}\label{alg:extract}
\small
\begin{algorithmic}[1]
\REQUIRE network \eqref{eq:net}, height $H\ge2$
\STATE $\eps\gets$ largest error on the probes,\; $c\gets\infty$,\; $P\gets\emptyset$
\FOR{each tree $\pi$ of height at most $H$ with output at most $\frac12$ when all costs are $0$}
\STATE for each coordinate find the message that achieves the minimum on $\pi$ when all costs are $1$; let $\boldsymbol\gamma$ be the output weights
\STATE \textsc{Follow}$(\pi,\boldsymbol\gamma,\boldsymbol\gamma)$
\ENDFOR
\STATE \textbf{if} $\eps<\frac14$ and $6\eps<c$ \textbf{then return} $P$
\STATE \textbf{else return} ``not certified''
\end{algorithmic}
\smallskip
\textsc{Follow}$(\pi,\boldsymbol\ell,\mathbf g)$: tree $\pi$ with action $a$ and trees $\pi_1,\dots,\pi_r$ of its subproblems; weights to the output through all coordinates ($\boldsymbol\ell$) and through the chosen ones ($\mathbf g$)
\begin{algorithmic}[1]
\STATE $\alpha_j(x)\gets$ coefficient of cost $x$ in coordinate $j$ at the root of $\pi$
\STATE $m_j\gets g_j\max_x\alpha_j(x)$,\; $j\gets\arg\max_jm_j$
\STATE \textbf{if} $\max_x\sum_i\ell_i\alpha_i(x)>2\eps$ \textbf{then} $c\gets\min(c,m_j)$ \textbf{else} $j\gets\arg\max_jg_j$
\STATE $F\gets\{f:\,g_j(\mathbf B_a)_{jf}>2\eps\}$ \hfill\emph{round: add fully or not at all}
\STATE add to $P$ the rule: action $a$ adds the features $F$
\STATE \textbf{for} $i=1,\dots,r$:\; \textsc{Follow}$(\pi_i,\,\mathbf W_{a,i}^{\top}\boldsymbol\ell,\;g_j(\mathbf W_{a,i})_{j,:})$
\end{algorithmic}
\end{algorithm}

\lead{Following one coordinate.} In \textsc{Follow} (\cref{alg:extract}), $\boldsymbol\ell$ is the
vector of the $\ell_j$, and $g_j$ is the product of the weights along the chosen coordinates, with
$h_{v,j}$ at the end. Hence $0\le g_j\le\ell_j$. By \cref{lem:facts}(c), for all relevant costs
$x,x'$ below $v$,
\begin{equation}\label{eq:share}
g_j\alpha_j(x)\le g_j\alpha_j(x')+4\eps .
\end{equation}
This is clear if $\alpha_j(x)\le \alpha_j(x')$, and otherwise
$g_j(\alpha_j(x)-\alpha_j(x'))\le\ell_j(\alpha_j(x)-\alpha_j(x'))\le4\eps$.

\begin{proof}[Proof of \cref{thm:cert}]
Consider a tree $\pi$ that the algorithm follows. It is correct by \cref{lem:sound}. Let $v$ be a
subproblem of $\pi$ and $j$ the coordinate chosen there. If some relevant cost lies below $v$, its
total coefficient is at least $1-2\eps>2\eps$ by \cref{lem:facts}(a). Hence $v$ is counted in the
definition of $c$, and $g_j\alpha_j(x)\ge c>6\eps$ for some cost $x$. This cost is relevant by
\cref{lem:facts}(b). By \eqref{eq:share}, $g_j\alpha_j(x')>2\eps$ for all relevant costs $x'$ below
$v$, in particular for those of the action at $v$. For irrelevant costs $g_j\alpha_j(x')\le
A(x')\le2\eps$. So the set $F$ consists exactly of the relevant features. If no relevant cost lies
below $v$, then $F$ is empty, which is also right. Thus every rule in $P$ is a correct action that
adds exactly its relevant features, and no value of the program is below the target.

It remains to show that no correct action is missing. If no instance has a solution there is nothing
to prove. Otherwise there is a correct tree, and it contains a correct action without subproblems.
Put this action at every subproblem of a given correct action $a$. The result is a correct tree of
height at most $2\le H$ with $a$ at the root. By \cref{lem:sound} the algorithm follows it, so $a$
is in $P$. Therefore the program solves every instance by exactly the correct trees, at their true
cost.
\end{proof}

\lead{Keeping the coordinates.} We can also record the coordinates that the algorithm follows, as in
\eqref{eq:rule}. The first part of the proof does not change. The rules found on a correct solution
$\pi$ fit together along $\pi$, so the program can carry out all correct solutions of height at most
$H$. On larger instances it may miss a combination of coordinates that does not occur in the probes.
For example, a network may write the distance alternately into two coordinates, and need one rule
for each direction. The second rule is used for the first time on a path with two edges, which has
height $3$. For this reason \cref{thm:main} needs probes of a larger height. Of the 240 certified
networks in \cref{sec:exp}, 235 give a program with coordinates that is exact at every size.

\begin{proof}[Proof of \cref{cor:explicit}]
Let $H=2$ and $\eps<1/(12d^2)$. We show that $6\eps<c$. Let $\pi$ be a tree that is followed. At its
root let $x$ be a relevant cost, if there is one. By \cref{lem:facts}(a) the chosen coordinate $j$
satisfies $\max_{x'}g_j\alpha_j(x')\ge\frac1d\sum_ig_i\alpha_i(x)\ge\frac{1-2\eps}d$. The maximum is
achieved at a relevant cost, because $(1-2\eps)/d>2\eps$. By \eqref{eq:share} every relevant cost
has coefficient at least $\frac{1-2\eps}d-4\eps$ in the chosen coordinate. Now let $v$ be a
subproblem of the root and $x'$ a relevant cost below it. This coefficient of $x'$ is a sum over the
$d$ coordinates of $v$, so the coordinate chosen at $v$ carries at least
$\frac1d\bigl(\frac{1-2\eps}d-4\eps\bigr)$. Subproblems without relevant costs are not counted in
$c$, by \cref{lem:facts}(b). Hence
\[
c\ge\frac1d\Bigl(\frac{1-2\eps}d-4\eps\Bigr),
\]
and this exceeds $6\eps$ if $\eps\,(6d^2+4d+2)<1$, which holds since $6d^2+4d+2\le12d^2$.
\end{proof}

\begin{proof}[Proof of \cref{thm:main}]
Now the program keeps the coordinates. Let $\sigma_k=(4d)^{-(k+1)}$ and assume $8\eps\le\sigma_H$.
As in the previous proof we follow coordinates down a correct tree, now of height at most $H$. At
the root some coordinate has $g_j\alpha_j(x)>\sigma_0$ for a relevant cost $x$, if there is one. If
the coordinate chosen at depth $k$ has $g_j\alpha_j(x)>\sigma_k$ for some $x$, then by
\eqref{eq:share} it has at least $\sigma_k-4\eps\ge\sigma_k/2$ for all relevant costs below. For a
cost below a given subproblem this is a sum over $d$ coordinates, one of which has at least
$\sigma_k/(2d)>\sigma_{k+1}$. Irrelevant costs have at most $2\eps<\sigma_k/2$. So rounding at
$\sigma_k/2$ at depth $k$ gives rules that add exactly the relevant features, and the rules found on
$\pi$ carry out $\pi$ at its true cost.

It remains to choose $H$. There are finitely many actions, coordinates and features, hence finitely
many sets of rules \eqref{eq:rule}. For every set $P$ that cannot carry out some correct tree,
choose such a tree $\pi_P$. Let $H$ be the largest height of the trees $\pi_P$. It depends only on the
actions, the features and $d$. Take the probes of all trees of height at most $H$, which are
finitely many, and $\eps_0=\sigma_H/8$. Suppose that a network is $\eps_0$-accurate on them, and let
$P$ be the program that we extract. Its rules are correct actions that add exactly their relevant
features, so its values are never below the target. If $P$ could not carry out some correct tree, it
could not carry out $\pi_P$. But $\pi_P$ has height at most $H$, so the network was followed on it, and
$P$ can carry it out. Hence $P$ carries out all correct trees at their true cost, and it is exact on
all instances.
\end{proof}

\lead{Remarks.} The hypotheses can be met for every $d$: the network in which every coordinate
computes the correct program and wrong actions have constant $1$ has error $0$ on all probes. For a
problem given by actions, a correct program exists by definition. The content of the theorems is
that the network contains it, along coordinates with weights that are not small, and that no
coordinate that matters holds only a part of the value.

\section{One Negative Weight}\label{app:mst}

A single coefficient $-1$ in front of a representation is enough to leave the class of pure dynamic
programs. This is known: \citet{jukna} observes that a construction of \citet{fgk} gives a tropical
circuit of size $O(n^3)$ with subtraction for spanning trees, and \citet{js19} prove the lower bound
for pure dynamic programs. We state the result for our networks and give a direct proof of the
recursion, which we also check in Lean.

\begin{proposition}\label{prop:mst}
Allow one coefficient $-1$ in \eqref{eq:net}. Then a network with finitely many shared rules, with
min aggregation, and with all other coefficients $0$ or $1$, computes the weight of the minimum
spanning tree of the complete graph $K_n$ exactly, for every $n$ and all edge weights. It has
$O(n^3)$ subproblems. Every pure dynamic program for this problem needs $2^{\Omega(\sqrt n)}$
operations.
\end{proposition}
\begin{proof}
Remove the nodes one at a time. To remove $v$, compute $m=\min_xw_{vx}$ over the remaining nodes
$x$, add $m$ to the result, and set
\[
w'_{ux}=\min\bigl(w_{ux},\;w_{uv}+w_{vx}-m\bigr)
\]
for all remaining pairs $u,x$. Each step uses minima, sums and one subtraction, with the same rules
for every $n$.

Let $vx^*$ be a cheapest edge at $v$. Some minimum spanning tree contains it, and contracting it
leaves the problem on the remaining nodes with weights $\min(w_{x^*x},w_{vx})$ for the edges at
$x^*$ and $w_{ux}$ for the others. For $u=x^*$ this is $w'_{x^*x}$, because $w_{x^*v}=m$. For
another pair $u,x$ the second term in the minimum is at least $\max(w_{uv},w_{vx})$, because both
$w_{uv}$ and $w_{vx}$ are at least $m$. In the contracted graph the edges $ux^*$ and $x^*x$ cost at
most $w_{uv}$ and $w_{vx}$. So, if we add an edge $ux$ with this weight, it is a most expensive edge
of the triangle $u,x^*,x$, and the weight of the minimum spanning tree does not change. Hence $w'$
and the contracted graph have minimum spanning trees of equal weight, and the claim follows by
induction. The lower bound is due to \citet{js19}.
\end{proof}

The recursion is the tropical form of a transformation used by \citet{fgk}. That subtraction adds
power is classical for arithmetic circuits \citep{valiant}. The problem that the network of
\cref{prop:mst} solves is not given by a recursion of the form \eqref{eq:dp} of polynomial size. So
the example shows that negative weights add expressive power, but it does not show that
\cref{thm:main} fails for them when the problem is a pure dynamic program. We also compared the
recursion with Kruskal's algorithm on 3000 random complete graphs with up to 12 nodes, without
differences.

\section{Recovering the Program from Examples}\label{app:search}

\lead{Reading the rules.} After ordinary training we do not know $\eps$ on the probes, and we use a
practical variant of \cref{alg:extract}. We follow the solutions that the network prefers on
training instances. At a subproblem let $\mu$ be the coefficient carried by the coordinate chosen at
the parent, with $\mu=1$ at the output. We choose the coordinate that carries the largest
coefficient of a cost, and call this coefficient $\mu'$. The rule keeps the features with
coefficient above $\mu'/2$. Features whose value is $0$ are skipped, since their coefficient has no
effect. If $\mu'\le\mu/(4d)$, no cost below matters. Then the rule adds nothing, and we follow the
coordinate with the largest weight. The factor $1/(4d)$ is the one in the proof of \cref{thm:main}.

\lead{Choosing among the rules.} Let $R_1,\dots,R_N$ be the rules found, the most used first, and
let $V$ be a set of labelled examples. The value of $\{R_1,\dots,R_n\}$ decreases with $n$. We take
the least $n$ for which no value on $V$ is too large, by bisection, and return $\{R_1,\dots,R_n\}$
if all values on $V$ are right. Otherwise we return nothing. The correct actions are not used.

\begin{proposition}
For given actions, features and $d$ there is a finite set $V$ of instances such that every set of
rules with the right values on $V$ is exact on all instances.
\end{proposition}
\begin{proof}
There are finitely many sets of rules. For each one that is not exact, put an instance on which it
is wrong into $V$.
\end{proof}
So the search cannot return a wrong program if the examples are suitable. We use random examples
instead, for which there is no such guarantee, and check the result as follows.

\section{An Example}\label{app:example}

We show the weights of a trained network and the program that we read from them. To avoid a
favourable choice we take the first seed for shortest paths with $d=4$ and ten irrelevant features
(\cref{tab:graphs}). The features are $\mathbf x_{uv}=(w_{uv},x_1,\dots,x_{10})$, where only the
edge weight $w_{uv}$ matters. After training, rounded to three digits,
{\footnotesize\setlength{\arraycolsep}{2.5pt}
\[
\mathbf U=\begin{pmatrix}\mathbf{1.048}&0.006&0.001&0.007\\0&0&0&0\\0&0&0&0\\0&0&0&0\end{pmatrix},\quad
\mathbf W=\begin{pmatrix}\mathbf{1.000}&0.091&0.084&0.042\\0&0&0.569&0.588\\0.002&0.070&0.045&0.055\\0.075&0&0&0\end{pmatrix},\quad
\mathbf B=\left(\begin{array}{c|c}\mathbf{1.982}&0\;\cdots\;0\\1.136&0.611\;\text{to}\;1.029\\0.457&0.174\;\text{to}\;0.413\\1.613&1.353\;\text{to}\;1.595\end{array}\right).
\]}
The first column of $\mathbf B$ belongs to $w_{uv}$, and the second block gives the range over the
ten irrelevant features. The output is $0.504\,h_{v,1}+1.163$. It reads almost only the first
coordinate, since the other three have weights below $10^{-4}$. These three start with values up to
$5.8$ at the nodes other than the source, and in the first round they change the first coordinate by
up to $1.2$. After the first round they stay between $-0.21$ and $0.02$ on the graphs that we
checked, with up to 1024 nodes, and change the first coordinate by at most $0.02$ in each round.

\lead{Reading the program.} We start at the output and follow the first coordinate. Its update is
\[
h_{v,1}\leftarrow\min\Bigl(1.048\,h_{v,1}+0.112+\dots,\;\min_{u\in\mathcal N(v)}\bigl(1.000\,h_{u,1}+1.982\,w_{uv}+0.002+\dots\bigr)\Bigr),
\]
where the dots stand for the small contributions of the other coordinates. In both messages the
largest coefficient of a cost arrives through the first coordinate, so we stay there. An edge weight
reaches the output with coefficient $0.504\cdot1.982=0.999$ and is kept. The ten irrelevant features
have coefficient $0$ in this coordinate and are dropped. The search returns three rules:
\begin{center}
\small
\begin{tabular}{lll}
\toprule
Action & Rule read from the network & Bellman--Ford\\
\midrule
start at the source & $h_{s,1}\leftarrow0$ & $D_s\leftarrow0$\\
stay at $v$ & $h_{v,1}\leftarrow h_{v,1}$ & $D_v\leftarrow D_v$\\
come from a neighbour $u$ & $h_{v,1}\leftarrow h_{u,1}+w_{uv}$ & $D_v\leftarrow D_u+w_{uv}$\\
\bottomrule
\end{tabular}
\end{center}
This is the Bellman--Ford algorithm. The numbers that are not exactly $0$ or $1$, such as $1.048$,
$0.112$ and $0.091$, are the reason why the network is only approximate. On grids with 1024 nodes
its mean error is $0.74\%$, and with 16384 nodes it is $15\%$. They are not part of the program,
which has no error.

\lead{All problems.} \cref{tab:programs} lists the rules that we read for each of the eight
problems, again from the first seed with $d=4$, ten irrelevant features and, for the six dynamic
programs, wrong actions. The program takes the minimum over all its rules and all options. In each
case it is the textbook recursion. None of the irrelevant features and wrong actions is left, and
the knapsack network has found that only the action that leaves an item out must add the value of
the item, although both actions see it.

\begin{table}[h]
\caption{Rules read from one trained network for each problem. All rules of a network use the same
coordinate $j$ of its $d=4$ coordinates, which we omit from $h$. Last column: networks with an exact
program in \cref{tab:ordinary,tab:graphs} that give the same rules once the coordinates are
forgotten.}
\label{tab:programs}
\centering\small
\renewcommand{\arraystretch}{1.25}
\begin{tabular}{lp{10.6cm}cr}
\toprule
& Rules read from the network & $j$ & Same rules\\
\midrule
Viterbi & $h_{0,y}\leftarrow\mathrm{init}_y+\mathrm{em}_{0,y}$;\quad $h_{t,y}\leftarrow h_{t-1,x}+\mathrm{tr}_{x,y}+\mathrm{em}_{t,y}$ & 2 & 59/59\\
alignment & $h_{0,0}\leftarrow0$;\quad $h_{i,k}\leftarrow h_{i-1,k-1}+\mathrm{sub}_{i,k}$;\quad $h_{i,k}\leftarrow h_{i-1,k}+\mathrm{del}_{i,k}$;\quad $h_{i,k}\leftarrow h_{i,k-1}+\mathrm{ins}_{i,k}$ & 2 & 60/60\\
matrix chain & $h_{i,i+1}\leftarrow0$;\quad $h_{i,k}\leftarrow h_{i,l}+h_{l,k}+c_{i,l,k}$ & 2 & 60/60\\
sorting & $h_{i,i+1,0}\leftarrow0$;\quad $h_{i,i+1,1}\leftarrow x_i$;\quad $h_{i,k,a}\leftarrow h_{i,l,b}+h_{l,k,a-b}$ & 2 & 60/60\\
knapsack & $h_{0,c}\leftarrow0$;\quad $h_{i,c}\leftarrow h_{i-1,c}+\mathrm{value}_i$ (leave out);\quad $h_{i,c}\leftarrow h_{i-1,c-\mathrm{weight}_i}$ (take) & 1 & 54/54\\
parsing & $h_{A,i,i+1}\leftarrow\mathrm{lex}_{A,i}$;\quad $h_{A,i,k}\leftarrow h_{B,i,l}+h_{C,l,k}+\mathrm{rule}_{A\to BC}$ & 3 & 60/60\\
shortest paths & $h_s\leftarrow0$;\quad $h_v\leftarrow h_v$;\quad $h_v\leftarrow h_u+w_{uv}$ & 1 & 80/80\\
BFS & $h_s\leftarrow0$;\quad $h_v\leftarrow h_v$;\quad $h_v\leftarrow h_u+w_{uv}$, with $w_{uv}=1$ & 1 & 71/72\\
\bottomrule
\end{tabular}
\end{table}

The remaining network for BFS has one more rule, which crosses an edge without adding its weight.
This rule only connects a coordinate to itself. No other rule leads to this coordinate, and the
output does not read it, so the rule is never used and the program is exact as well. The 240
certified networks of \cref{tab:cert} also give the rules of \cref{tab:programs} for their problems,
for every $d$.

\section{Deciding Whether a Program is Exact}\label{app:judge}

This procedure knows the algorithm. It is used only to evaluate the experiments. We assume
non-negative costs. Rules that make a correct action and add all relevant features and some others
can only make a value too large, so they are harmless by themselves. However, they may occur in a
tree together with a bad rule. All other rules that are not correct are called \emph{bad}: they make
a wrong action, or do not add a relevant feature.

\begin{proposition}\label{prop:judge}
A program is exact on all instances with non-negative costs if and only if it can carry out no tree
with a bad rule, and can carry out every correct tree with correct rules only.
\end{proposition}
\begin{proof}
If both conditions hold, the program uses exactly the correct trees at their true cost, besides
trees that cost too much. Conversely, suppose that it can carry out a tree with a bad rule, and
consider the instance in which this tree is the only solution. If the tree contains a wrong action,
the target is $+\infty$ and the value of the program is finite. Otherwise some relevant feature is
not added. Set this cost to $1$ and all others to $0$. The target is $1$ and the value is $0$.
Finally, suppose that some correct tree cannot be carried out with correct rules only. On its
instance set all relevant costs to $0$ and all others to $1$. The target is $0$, and the value of
the program is at least $1$ or infinite.
\end{proof}

Both conditions can be decided. For a tree, consider the set of coordinates in which the program can
carry it out with correct rules. This set depends only on the action at the root and on the sets of
the subtrees, so all sets that occur are found by closing under the actions, and there are at most
$2^d$. The first condition is decided in the same way.

For graphs the instances are more special, and we use a criterion for a given size. A program equals
$T$ rounds of the Bellman--Ford algorithm at every node other than the source, on every graph with
non-negative weights, if and only if it has no derivation with $T$ rounds that starts at a node
other than the source or crosses an edge without adding its weight, and for every $k$ with $1\le
k\le T$ it has a derivation with $T$ rounds that adds the weights of exactly $k$ edges. We check
this for all $T\le16383$, which covers all graphs with at most 16384 nodes.

\section{Experimental Details}\label{app:exp}

\lead{Problems.} All costs are drawn uniformly from $[0,1]$, unless stated otherwise. An instance
for training has at most the following size, and the examples for the search are at most twice as
large.
\begin{itemize}[nosep,leftmargin=*]
\item \emph{Viterbi decoding}: 3 transitions and 1 to 3 states. The features are the transition and
  the emission cost. Wrong actions: keep the old state, go back to the start, skip a step.
\item \emph{String alignment}: 3 symbols in each string, with a separate cost for every operation at
  every position. Wrong actions: an operation that advances by a wrong number of symbols.
\item \emph{Matrix chain}: 4 matrices, with a random cost for every split $(i,k,j)$ in place of a
  product of dimensions. Wrong actions: use the left or the right part twice.
\item \emph{Sorting by merging}: 4 items, split at random points. Merge sort compares items, but it
  becomes a pure dynamic program on partial sums. Let $S(k)$ be the sum of the $k$ smallest items of
  a list. For a list that is split in two parts,
  $S(k)=\min_{a+b=k}(S_{\mathrm{left}}(a)+S_{\mathrm{right}}(b))$, and the $k$-th item in sorted
  order is $S(k)-S(k-1)$. Wrong actions: ask the right part for one or two items too few.
\item \emph{Knapsack}: 4 items with integer weights from 1 to 4 and capacity up to twice the number
  of items. We minimise the value of the items that are left out, which is the total value minus the
  usual maximum. Both actions see the value of the item. The action that leaves it out must add it,
  and the action that takes it must not. Wrong actions: take an item without using capacity, take it
  and restore the full capacity, leave out one item and drop two.
\item \emph{Parsing}: 4 words and a grammar in Chomsky normal form with 1 or 2 nonterminals and
  random costs for all rules. Wrong actions: use the left or the right part twice, use the wrong
  nonterminal for the right part.
\end{itemize}
A wrong action has the same features as the correct action that it imitates. The labels come from a
reference implementation.

\lead{Hyperparameters.} \cref{tab:hyper} lists the values for all experiments. They were fixed on
development seeds before the final runs, and so was the search of \cref{app:search}. For random
instances and for graphs, the learning rate was chosen among $0.1$, $0.05$, $0.02$ and $0.005$, on
instances that are not used for the results. For graphs the chosen value is the largest of the grid.
For CLRS-30 we use the values for graphs without tuning them again. During training the minimum over
$x_1,\dots,x_n$ is replaced by $-\tau\ln\sum_ke^{-x_k/\tau}$, which tends to it for $\tau\to0$. The
temperature $\tau$ decreases exponentially during the first part of the training, and then remains
constant.

\begin{table}[h]
\caption{Hyperparameters. The learning rate decreases from the first to the second value with a
cosine schedule. Costs are multiplied by the given factors, and the factor changes from batch to
batch.}
\label{tab:hyper}
\centering\small
\begin{tabular}{lccc}
\toprule
& probes & random instances & graphs and CLRS-30\\
\midrule
hidden dimension $d$ & 2, 4, 8, 16 & 2, 4 & 4, 16\\
seeds & 10 & 10 & 20\\
seeds without training & -- & 100 & 100\\
steps & 15000 & 6000 & 6000\\
batch & 400 probes & 16 instances & 32 graphs\\
learning rate (Adam) & $0.05\to0.0005$ & $0.05\to0.001$ & $0.1\to0.001$\\
temperature $\tau$ & $0.3\to0.005$ & $0.3\to0.01$ & $0.3\to0.01$\\
part of the steps in which $\tau$ decreases & $60\%$ & $70\%$ & $70\%$\\
factors for the costs & 3 & 1, 3, 10 & 1, 5 (BFS: 1, 0.2)\\
gradient clipping (norm) & -- & -- & 100\\
\bottomrule
\end{tabular}
\end{table}

\begin{table}[h]
\caption{Networks that satisfy the hypotheses of \cref{thm:cert}, out of 40 per problem
($d=2,4,8,16$ with 10 seeds each), largest $\eps$ and smallest $c$. Trained on the probes with ten
irrelevant features and wrong actions.}
\label{tab:cert}
\centering\small
\setlength{\tabcolsep}{4.5pt}
\begin{tabular}{lrrrrr}
\toprule
& $H$ & probes & certified & largest $\eps$ & smallest $c$\\
\midrule
Viterbi & 5 & 701 & 40/40 & 0.0013 & 0.04\\
alignment & 4 & 5335 & 40/40 & 0.0008 & 0.13\\
matrix chain & 4 & 10070 & 40/40 & 0.0018 & 0.30\\
sorting & 3 & 2943 & 40/40 & 0.0010 & 0.25\\
knapsack & 5 & 2280 & 40/40 & 0.0094 & 0.07\\
parsing & 3 & 393 & 40/40 & 0.0027 & 0.21\\
\bottomrule
\end{tabular}
\end{table}

\lead{Networks trained on the probes (\cref{tab:cert}).} We list all trees of height at most $H$ and
their probes. For trees with a wrong action only costs $0$ are needed, because the output is
monotone in the costs. On these the error is zero if the output is at least $1$, and otherwise the
distance to $1$. There is one message for each action. The entries of $\mathbf W$ and the output
weights are initialised uniformly in $[0.5,1.5]/d$, those of $\mathbf B$ in $[0,1]$ and those of
$\mathbf b$ in $[0,2]$. Weights that become negative are set to $0$ after every step. The loss is
the mean of the pseudo-Huber loss over the batch, plus $0.1$ times its maximum over the batch. All
costs are multiplied by $3$, so that an error $e$ counts as $\eps=e/3$. Errors are computed in
double precision, without interval bounds. As a check of the code we ran each certified program on
50 random instances, without errors.

\lead{Ordinary training (\cref{tab:ordinary}).} There are 512 training instances. Initialisation and
loss are as above, without the maximum. The rules are read from 128 training instances. Eight
programs agree with the 200 examples and are nevertheless wrong. All of them come from networks that
were not trained, and this is why we check the result with the procedure of \cref{app:judge}. The
training error in the text is the largest absolute error over the training instances with costs in
$[0,1]$.

\lead{Graphs (\cref{tab:graphs}).} The network is the message-passing network of \cref{sec:setting},
with different matrices $\mathbf U$ and $\mathbf W$ and learnt initial representations for the
source and for all other nodes. There are 2000 training graphs. Of these, 1800 are connected
Erd\H{o}s--R\'enyi graphs with 4 to 16 nodes and edge probability $\min(1,2\ln n/n)$, and 200 are
paths with 2 to 16 nodes. Weights are uniform in $[0,1]$ for shortest paths and equal to $1$ for
BFS. A graph is read after the number of rounds after which the Bellman--Ford algorithm no longer
changes, at all nodes other than the source. This number is not known to the network. If we read
random graphs with 16 nodes after 15 rounds instead, the median error grows from $1.0\%$ to $1.5\%$
for shortest paths and from $0.08\%$ to $0.20\%$ for BFS, whereas the programs remain exact. The
rules are read from 130 training graphs, and the search uses 200 further graphs with at most 16
nodes. There are 10 test graphs of each kind and size, and 3 with 1024 nodes. Errors are relative,
averaged over the nodes and then over graphs, and \cref{tab:graphs} gives medians over 20 seeds. On
networks that were not trained the search finds an exact program in 11 of 100 cases for BFS with
$d=4$ and no irrelevant features, and in none of the other 700.

For \cref{fig:edges} we fix the messages that achieve the minimum on a path and differentiate the
output with respect to the edge weights, at weight $1$ for BFS and $\frac12$ for shortest paths. The
last node is read after as many rounds as there are edges.

\begin{table}[h]
\caption{Networks with and without the constraint, over the first four problems of
\cref{tab:ordinary} and $d=2,4$, with 10 seeds each. Number of networks (out of 80) with relative
error below $1\%$ on test instances of the training size, and median error (\%) with irrelevant
features and wrong actions at the training size and at four times that size.}
\label{tab:sign}
\centering\small
\setlength{\tabcolsep}{4pt}
\begin{tabular}{lrrrr}
\toprule
& \multicolumn{2}{c}{error below $1\%$} & \multicolumn{2}{c}{median error}\\
& clean & irrelevant & same size & $4\times$\\
\midrule
$\mathbf W,\mathbf B\ge0$ & 80 & 80 & 0.01 & 2.7\\
free, same initialisation & 80 & 67 & 0.31 & 6.7\\
free, random signs & 75 & 29 & 3.39 & 27.9\\
\bottomrule
\end{tabular}
\end{table}

\lead{Cost of the constraint (\cref{tab:sign}).} Networks with non-negative weights are less
expressive, since their output is a monotone and concave function of the costs. Pure dynamic
programs have the same property, so for them nothing is lost in principle. We compare with the same
networks without the constraint, trained from the same initialisation or from weights with random
signs. On these problems the constraint does not hurt, and it helps with irrelevant features and
wrong actions. This does not show that it is harmless in general. The data are those of ordinary
training. The learning rates $0.05$ (non-negative), $0.02$ (free, same initialisation) and $0.05$
(free, random signs) were chosen among $0.1$, $0.05$, $0.02$ and $0.005$. The error is the mean
absolute error divided by the mean optimal value, on 200 instances that were used neither for
training nor for choosing the learning rates. With 20000 training steps instead of 6000, 40 of 40
constrained networks have an error below $1\%$, against 35 and 28 of the free ones. If the negative
weights of the free networks are set to $0$ after training, the search still finds an exact program
in 152 (same initialisation) and 115 (random signs) of 160 networks, and a wrong one in 2 and 0.

\section{Larger Instances and CLRS-30}\label{app:large}

\lead{Programs and errors up to 1024 nodes.} \cref{tab:graphs} shows the number of exact programs
for each setting, and the error of the networks on graphs with 1024 nodes.

\begin{table}[h]
\caption{Training on graphs with at most 16 nodes: networks with a program that is exact on all
graphs with up to 16384 nodes, and median relative error (\%) of the \emph{networks} on random
(Erd\H{o}s--R\'enyi) graphs and grids with 1024 nodes. There are $K$ irrelevant features.}
\label{tab:graphs}
\centering\small
\setlength{\tabcolsep}{5pt}
\begin{tabular}{lrrrrr}
\toprule
& & & exact & \multicolumn{2}{c}{network error}\\
& $d$ & $K$ & program & random & grid\\
\midrule
shortest paths & 4 & 0 & 20/20 & 1.45 & 0.90\\
& 4 & 10 & 20/20 & 0.15 & 0.75\\
& 16 & 0 & 20/20 & 1.38 & 0.75\\
& 16 & 10 & 20/20 & 0.18 & 0.73\\
\midrule
BFS & 4 & 0 & 20/20 & 0.05 & 0.57\\
& 4 & 10 & 20/20 & 0.02 & 0.85\\
& 16 & 0 & 17/20 & 0.04 & 1.46\\
& 16 & 10 & 15/20 & 0.33 & 56.03\\
\bottomrule
\end{tabular}
\end{table}

\begin{figure}[h]
\centering
\includegraphics[width=.55\linewidth]{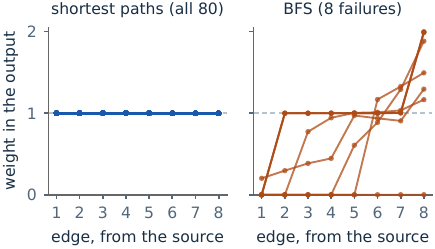}
\caption{Derivative of the output with respect to each edge weight, at the end of a path with 8
edges, with one line per network. Left: all networks for shortest paths. Right: the 8 networks for
BFS that give no program. All these networks return the right distance up to $3.1\%$. An algorithm
that counts every edge once has all derivatives equal to $1$ (dashed).}
\label{fig:edges}
\end{figure}

\lead{BFS networks without a program.} To see what the 8 networks for BFS compute that give no
program, we take paths with 3 to 15 edges and differentiate the output at the last node with respect
to each edge weight (\cref{fig:edges}). All derivatives are equal to $1$ if the network counts every
edge once. In the 80 networks for shortest paths they are between $0.998$ and $1.007$. In each of
the 8 networks for BFS some derivative is off by more than $0.7$, while the output is within $3.1\%$
of the distance. For example, one of these networks adds a constant at each step: if we raise all
weights from $1$ to $1.2$, its output at the end of a path with 8 edges is still $8.0$. We note that
this does not always prevent the recovery, since for each length at most 10 of the other 72 networks
for BFS show the same behaviour.

\lead{Wrong actions on graphs.} For every directed edge $u\to v$ we add an option at $v$, a jump
from a random node that is not a neighbour of $v$, if there is one. It has the same weight as the
edge, its own random irrelevant features, and its own matrices $\mathbf W_a$ and $\mathbf B_a$. The
remaining settings are those of the networks with ten irrelevant features. We recover an exact
program from 40 of 40 networks for shortest paths. For BFS we recover it from 17 of 20 networks with
$d=4$ and from 10 of 20 with $d=16$. All 40 networks for BFS have an error above $1.2$ at some node
of the training graphs, also those with an exact program, so the training error does not explain the
13 failures. No program that is returned is wrong.

\lead{Graphs with 16384 nodes.} We take the 160 networks of \cref{tab:graphs}, which were trained on
graphs with at most 16 nodes, and test them together with their programs on graphs that are a
thousand times larger: three random (Erd\H{o}s--R\'enyi) graphs, three small-world (Watts--Strogatz)
graphs with four neighbours and $10\%$ rewired edges, and three grids of $128\times128$ nodes.
Networks and programs run for as many rounds as the Bellman--Ford algorithm needs, which is up to
273. The distances are computed with an independent implementation of Dijkstra's algorithm.
\cref{tab:large} shows the results. All 152 programs return the correct distance of every node.
Moreover, they satisfy the criterion of \cref{app:judge} for all $T\le16383$, so they are exact on
all graphs with at most 16384 nodes and not only on those that we tried. The networks have a small
error on random and small-world graphs, where few rounds are needed. On the grids small errors in
the coefficients are multiplied over more than 250 rounds. The output of many networks then
diverges, although the exact algorithm is still in their parameters.

\begin{table}[h]
\caption{Networks trained on at most 16 nodes and tested on 16384 nodes: programs that are exact on
all graphs of this size, out of the programs that were found, their largest error, and median
relative error (\%) of the networks, with 20 networks per row.}
\label{tab:large}
\centering\small
\begin{tabular}{lrrccrrr}
\toprule
& & & \multicolumn{2}{c}{programs} & \multicolumn{3}{c}{network error}\\
& $d$ & $K$ & exact & largest error & random & small-world & grid\\
\midrule
shortest paths & 4 & 0 & 20/20 & 0 & 2.15 & 0.38 & 11.5\\
& 4 & 10 & 20/20 & 0 & 0.31 & 0.21 & $>1000$\\
& 16 & 0 & 20/20 & 0 & 2.00 & 0.35 & 11.6\\
& 16 & 10 & 20/20 & 0 & 0.48 & 0.15 & 15.5\\
\midrule
BFS & 4 & 0 & 20/20 & 0 & 0.03 & 0.05 & $>1000$\\
& 4 & 10 & 20/20 & 0 & 0.01 & 0.08 & $>1000$\\
& 16 & 0 & 17/17 & 0 & 0.03 & 0.04 & $>1000$\\
& 16 & 10 & 15/15 & 0 & 0.18 & 0.80 & 125.6\\
\bottomrule
\end{tabular}
\end{table}

\lead{Long sequences.} For Viterbi decoding we take the 60 networks of \cref{tab:ordinary}, which
were trained on at most 3 transitions, and test them on ten random sequences with 3 states and up to
16384 transitions. Networks that were trained with irrelevant features or wrong actions are offered
the same kind of options. The transition costs are drawn again at every step, whereas in the
training instances they are the same at all steps. With 16384 transitions the median error is
between $20\%$ and $73\%$ for the networks without wrong actions, depending on the setting, and
close to $100\%$ for those with wrong actions. The latter fail already with 16 transitions, because
the constant that they add to a wrong action does not grow with the length of the sequence. On long
sequences it is cheaper to accept the constant and to start again from the first step. If we remove
only this action from the networks, their median error with 16 transitions falls from $58\%$ to less
than $0.1\%$. The 59 programs agree with the usual recursion up to rounding errors of the
arithmetic. By \cref{prop:judge} they are exact for every length.

\lead{CLRS-30.} We also train new networks on data from the CLRS-30 benchmark \citep{clrs}, with its
samplers, its split and its metric: 1000 training graphs with 16 nodes and 32 test graphs with 64
nodes, to which we add 8 graphs with 256 nodes. We consider the tasks that are pure dynamic programs
on a graph, namely BFS, Bellman--Ford and shortest paths in directed acyclic graphs. Dijkstra's
algorithm has the same inputs and targets as Bellman--Ford. The networks are supervised with the
final distances only, without hints. Some nodes cannot be reached from the source, and on these we
ask for an output of at least $10$. An output of at least $8$ is read as ``not reachable'', where
$6$ is the largest distance in the training data. Predecessors are read from the distances, as the
neighbour that achieves the minimum, and compared with those of the benchmark. The remaining
settings are those of \cref{tab:graphs}, and were not tuned again.

\begin{table}[h]
\caption{CLRS-30: networks with a program that is exact on all graphs with at most 1024 nodes, and
accuracy (\%) of the predecessors, for the networks (mean and worst of 20 seeds) and for their
programs (worst).}
\label{tab:clrs}
\centering\small
\begin{tabular}{lrcrrrrrr}
\toprule
& & & \multicolumn{3}{c}{64 nodes} & \multicolumn{3}{c}{256 nodes}\\
& $d$ & exact & mean & worst & program & mean & worst & program\\
\midrule
BFS & 4 & 20/20 & 100.00 & 99.95 & 100 & 100.00 & 100.00 & 100\\
& 16 & 14/20 & 97.15 & 43.85 & 100 & 97.44 & 48.78 & 100\\
Bellman--Ford & 4 & 20/20 & 99.98 & 99.66 & 100 & 99.73 & 98.78 & 100\\
& 16 & 20/20 & 98.63 & 73.88 & 100 & 96.72 & 43.85 & 100\\
DAG shortest paths & 4 & 20/20 & 99.98 & 99.90 & 100 & 99.86 & 99.46 & 100\\
& 16 & 20/20 & 99.98 & 99.80 & 100 & 99.68 & 96.97 & 100\\
\bottomrule
\end{tabular}
\end{table}

\cref{tab:clrs} shows the results. We recover an exact program from 114 of 120 networks, and it
finds all predecessors in the test sets. The other six networks return nothing. As in
\cref{sec:exp}, they are networks for BFS with $d=16$. We do not compare with the results of other
models on this benchmark, since our networks are aligned with the problem and predict distances
instead of predecessors. The other dynamic programs in CLRS-30, such as matrix chain multiplication,
are not included, because their inputs are not the costs of the options. For example, the benchmark
gives the dimensions of the matrices, and the network would have to multiply them.

\section{Correspondence with the Lean Development}\label{app:lean}

The development uses Lean 4 and Mathlib. It contains no \lean{sorry}, and the main theorems depend
only on the three standard axioms \lean{propext}, \lean{Classical.choice} and \lean{Quot.sound}.
\begin{center}
\footnotesize\setlength{\tabcolsep}{4pt}
\begin{tabular}{lll}
\toprule
In the text & Lean name & File\\
\midrule
\cref{thm:main} & \lean{Mix.common}, applied to \lean{Mix.hard} & \lean{Soft.lean}\\
\cref{thm:cert} & \lean{Mix.Eval.certified\_all} & \lean{Soft.lean}\\
\cref{thm:cert} with coordinates, height at most $H$ & \lean{Mix.Eval.certified} & \lean{Soft.lean}\\
\cref{cor:explicit} & \lean{Mix.Eval.explicit} & \lean{Soft.lean}\\
Properties (P1) and (P2) & \lean{Mix.Eval}, \lean{Mix.hard} & \lean{Soft.lean}\\
\cref{lem:facts} & \lean{Mix.Eval.best\_facts} & \lean{Soft.lean}\\
The hypotheses can be met (min) & \lean{Mix.mixing\_met} & \lean{Mixing.lean}\\
\cref{prop:mst}, the recursion & \lean{Mst.eliminate}, \lean{Mst.mst\_correct} & \lean{SpanningTree.lean}\\
\cref{prop:judge} & \lean{Mix.exact\_iff\_judge} & \lean{Judge.lean}\\
Criterion for graphs in \cref{app:judge} & \lean{exact\_iff} & \lean{ShortestPath.lean}\\
\bottomrule
\end{tabular}
\end{center}
Actions are called \lean{Moves} in the code. An instance is represented in Lean by its unfolding,
that is, by a finite list of options at each subproblem, each with an action, its features and its
subproblems. The measured quantities enter \cref{thm:cert} as hypotheses. The set of probes in Lean
is slightly larger than in \cref{tab:probes}: it also contains copies in which the same relevant
cost is $0$ twice, and solutions with a wrong action and other costs. The proofs in \cref{app:mix}
do not need these instances. For \cref{cor:explicit}, Lean proves that suitable coordinates exist,
whereas the text shows that \cref{alg:extract} finds them. The Python code that measures them, and
the code that decides the conditions of \cref{prop:judge} and of the criterion for graphs, are not
verified. For \cref{prop:mst}, Lean covers the correctness of the recursion for every $n$ and all
real weights. The lower bound is cited, and that the recursion is a network \eqref{eq:net} with one
coefficient $-1$ can be read off its definition.
\end{document}